\documentclass[11pt,a4paper]{article}
\usepackage[utf8]{inputenc}
\usepackage[T1]{fontenc}
\usepackage{libertine}\usepackage[libertine]{newtxmath}
\usepackage[margin=2.2cm]{geometry}
\usepackage{booktabs}
\usepackage{tabularx}
\usepackage{array}
\usepackage{xcolor}
\usepackage{graphicx}
\usepackage{tikz}
\usetikzlibrary{arrows.meta,positioning,fit,shapes.geometric}
\usepackage{enumitem}
\setlist{itemsep=1pt,topsep=3pt}
\usepackage{colortbl}
\usepackage[most]{tcolorbox}
\usepackage{titlesec}\usepackage{needspace}\usepackage{microtype}
\usepackage[labelfont={bf,color=main},font=small]{caption}
\definecolor{main}{HTML}{1F4E79}\definecolor{accent}{HTML}{C55A11}\definecolor{light}{HTML}{EAF1F8}
\usepackage[colorlinks,linkcolor=main,citecolor=main,urlcolor=accent]{hyperref}
\titleformat{\section}{\color{main}\sffamily\Large\bfseries}{\thesection}{0.6em}{}[{\color{main!35}\titlerule[0.6pt]}]
\titleformat{\subsection}{\color{main}\sffamily\large\bfseries}{\thesubsection}{0.6em}{}
\titleformat{\paragraph}[runin]{\color{main}\sffamily\normalsize\bfseries}{}{0pt}{}
\titlespacing*{\section}{0pt}{2.2ex plus .5ex}{1.1ex}
\titlespacing*{\subsection}{0pt}{1.6ex plus .4ex}{.7ex}
\titlespacing*{\paragraph}{0pt}{1.0ex plus .3ex}{0.7em}
\arrayrulecolor{main!60}
\let\oldsection\section\renewcommand{\section}{\needspace{6\baselineskip}\oldsection}
\setlist[itemize]{label={\color{accent}\textbullet}}\setlist[enumerate]{label={\color{accent}\bfseries\arabic*.}}
\usepackage{url}
\hypersetup{pdftitle={Session Master Kit: Running a Long-Lived Autonomous Loop},pdfauthor={Leszek Sliwko}}
\begin{document}
\begin{tcolorbox}[enhanced,colback=main,colframe=main,sharp corners,boxrule=0pt,left=6mm,right=6mm,top=5mm,bottom=5mm]
{\color{white}\sffamily\centering{\LARGE\bfseries Session Master Kit:\\[2pt]Running a Long-Lived Autonomous Loop\par}\vspace{3mm}
{\normalsize\bfseries Leszek Sliwko\par}{\small Standard Chartered Bank, London, United Kingdom\par
\hypersetup{urlcolor=white}\href{mailto:lsliwko@gmail.com}{lsliwko@gmail.com}\quad ORCID: \href{https://orcid.org/0000-0002-1927-8710}{0000-0002-1927-8710}\par}}
\end{tcolorbox}
\begin{tcolorbox}[enhanced,colback=light,colframe=light,borderline west={3pt}{0pt}{accent},sharp corners,boxrule=0pt,left=4mm,right=3mm,top=2mm,bottom=2mm]\small{\color{main}\bfseries Abstract.}
A coding agent can work for hours, yet lose a decision that still governs its work when a session restarts or its conversation is summarized.
Session Master Kit is an open-source tool that treats the model's context window as a temporary cache.
An append-only ledger keeps tasks, questions and the developer's decisions available across sessions.
One master session plans and checks the work of agents from several providers.
One developer used the kit across six projects. By December 27, 2026, 1{,}975 of 2{,}083 tasks were done.
A local search of past conversations, reports and failures returned the right fact among the first five results for 19 of 20 questions written by the tool's developers, up from 11.
A hook can delay compaction while the master updates its handover. Coding agents can pass work to successors, while reviewers and research agents can use larger windows.
In trials on ten changes, two reviews with a larger window and revised instructions found 17 of 20 planted faults each, compared with 14 and 13 in two runs that required compaction.
Between two recorded periods, average context per request in the main sessions fell from about 380k to 185k tokens.
For a week of recorded requests to Anthropic models, a 5min cache would have raised estimated input cost by 45\% over the mix in use, mostly 1h.
In a replay of 146 test jobs, letting the queue choose machines and revise its plan cut idle time while work waited from 172min to 8min.
Across 356 test runs, failures followed by passes on unchanged files helped identify eight causes of flaky results in 13 test files.
Reviewers grade findings so that critical and major faults hold up release while minor ones stay on record.
Deliberate breaches tested whether the checks on 15 rules worked.
\end{tcolorbox}

\section{Introduction}

A developer approves a change, a worker starts it and another session takes over the next day.
The successor needs to know what was approved, which files changed and which tests still have to run.
Keeping the entire conversation would carry those facts forward at a cost.
A coding agent based on a large language model (LLM) processes its input again on each request, even when the provider charges less for reading cached text.
Once the \emph{context window} fills, the host can replace the conversation with a summary, a step called \emph{compaction}, or the developer can start another session.
Either way, details can disappear.

Session Master Kit began as an exercise in reducing repeated input by clearing the context often.
The practical question became which facts a new session would need and where it could find them.

The kit treats the context window as a temporary cache.
To keep decisions available when work lasts several days, it records pending tasks, questions and the developer's answers in an append-only ledger.
A hook can delay compaction while the master updates its handover (Section~\ref{sec:persist}).
When a new session takes over, the master lock assigns it a higher claim number. Commands that check this number reject writes under an earlier claim (Section~\ref{sec:setting}).

The master gives each worker a brief and can recover earlier instructions by searching the logs. The improved search put the answer in the first five results for 19 of 20 questions about past work.

The work that must survive a reset depends on the role of the agent.
A coding agent can leave a working copy and a status file. A reviewer also needs to remember how a change in one file affects another.
This report compares context handling across roles. It also estimates that a 5min cache would have cost 45\% more for a week of input than the lifetimes in use.

One developer used this arrangement across six projects.
Critical and major findings required repairs before release. Minor findings could wait. Tests deliberately broke 15 rules to check their enforcement. Repeating failures on unchanged files helped trace flaky results to eight causes.
These records provide the basis for seven design principles and two lessons about reviews.

\section{Setting}
\label{sec:setting}

\paragraph{Terms.}
A \emph{session} is one conversation of a coding host (for example, Claude Code or OpenAI Codex) with a model.
The \emph{master} is the session authorized to manage tasks and questions. The developer can answer through the dashboard or in chat.
A \emph{worker} is an agent that receives a written \emph{brief} with its task, constraints, work folder and status file.
A \emph{hook} is a script that the host runs on an event such as a tool call or a planned compaction. It can add text or block an action.
The \emph{start load} is the text a session reads before work begins, including the project instructions and rules, and for the master, the handover and index of memory notes.

\begin{figure}[ht]
\centering
\begin{tikzpicture}[
  box/.style={draw=main,fill=light, rounded corners=2pt, align=center, minimum height=8mm, font=\small, inner sep=3pt},
  store/.style={draw=accent,fill=accent!10, cylinder, shape border rotate=90, aspect=0.15, align=center, font=\small, minimum height=9mm, inner sep=2pt},
  arr/.style={-{Stealth[length=2mm]}, thick, main},
  darr/.style={{Stealth[length=2mm]}-{Stealth[length=2mm]}, thick, main}]
\node[box] (h) at (0,0) {Human\\(decides, approves)};
\node[box] (m) at (5,0) {Master session\\(plans, reviews, merges)};
\node[box] (w1) at (10.2,0.55) {Worker 1 (own copy)};
\node[box] (w2) at (10.2,-0.55) {Worker $n$ (own copy)};
\node[draw=main!45, rounded corners=3pt, fit=(w1)(w2), inner sep=3pt] (ws) {};
\node[store] (l) at (0.6,-2.7) {Ledger\\(tasks, questions)};
\node[store] (n) at (3.9,-2.7) {Handover and\\memory notes};
\node[store] (i) at (7.1,-2.7) {Inbox and\\status files};
\node[store] (s) at (10.7,-2.7) {Search index\\(code, documents, logs)};
\draw[darr] (h) -- node[above, font=\scriptsize]{questions} node[below, font=\scriptsize]{answers} (m);
\draw[arr] (m) -- node[above, font=\scriptsize]{briefs} (ws);
\draw[darr] (m.south west) -- (l.north);
\draw[darr] (m.south) -- (n.north);
\draw[arr] (i.north) -- (m.south east);
\draw[arr] (ws.south west) -- node[below right=-1pt and -1pt, font=\scriptsize]{reports} (i.north east);
\draw[arr, dashed] (ws.south) -- node[right, font=\scriptsize]{search} (s.north);
\end{tikzpicture}
\caption{The master sends briefs to workers and asks the developer for decisions. Files and local databases carry state between sessions. Both master and workers can search the indexes.}
\label{fig:arch}
\end{figure}
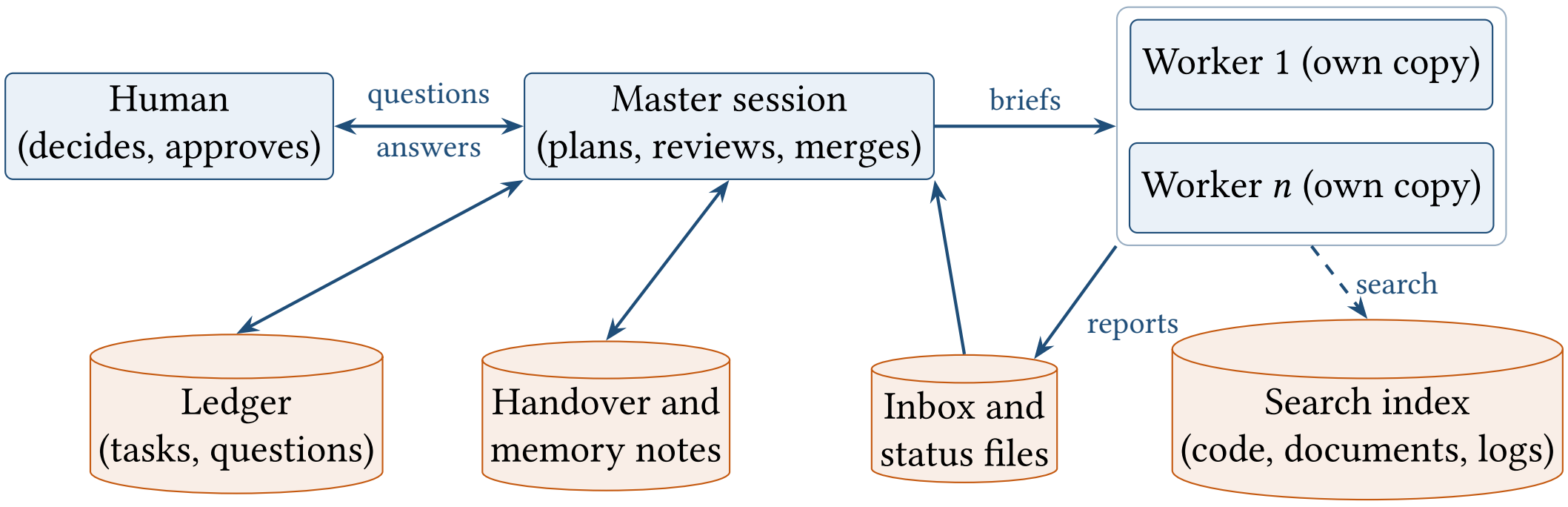

\paragraph{Architecture.}
Figure~\ref{fig:arch} shows the parts.
The kit uses the Python standard library and provides a command line, a local web dashboard and hooks for several hosts.
All shared state is in plain files and local databases, so a session of any provider can continue the work of another.
One session at a time holds the master role. The lock records the process, its start time and a counter that increases with each claim. A protected write that supplies a claim number must match the current number.

\paragraph{Projects.}
The kit began in a research project and grew into a tool for coordinating development on a large Java application (project~A).
The kit itself and project~A were the first to share the ledger.
Four more projects joined from December 22, 2026, including a second Java application (project~B) and three research projects.
Project~B began in 2024 and has used the kit since December 22. The kit itself is developed by the loop it coordinates.

\begin{figure}[t]
\centering
\begin{minipage}[c]{0.44\textwidth}
\centering
\fcolorbox{main!40}{white}{\includegraphics[width=\dimexpr\linewidth-2\fboxsep-2\fboxrule\relax]{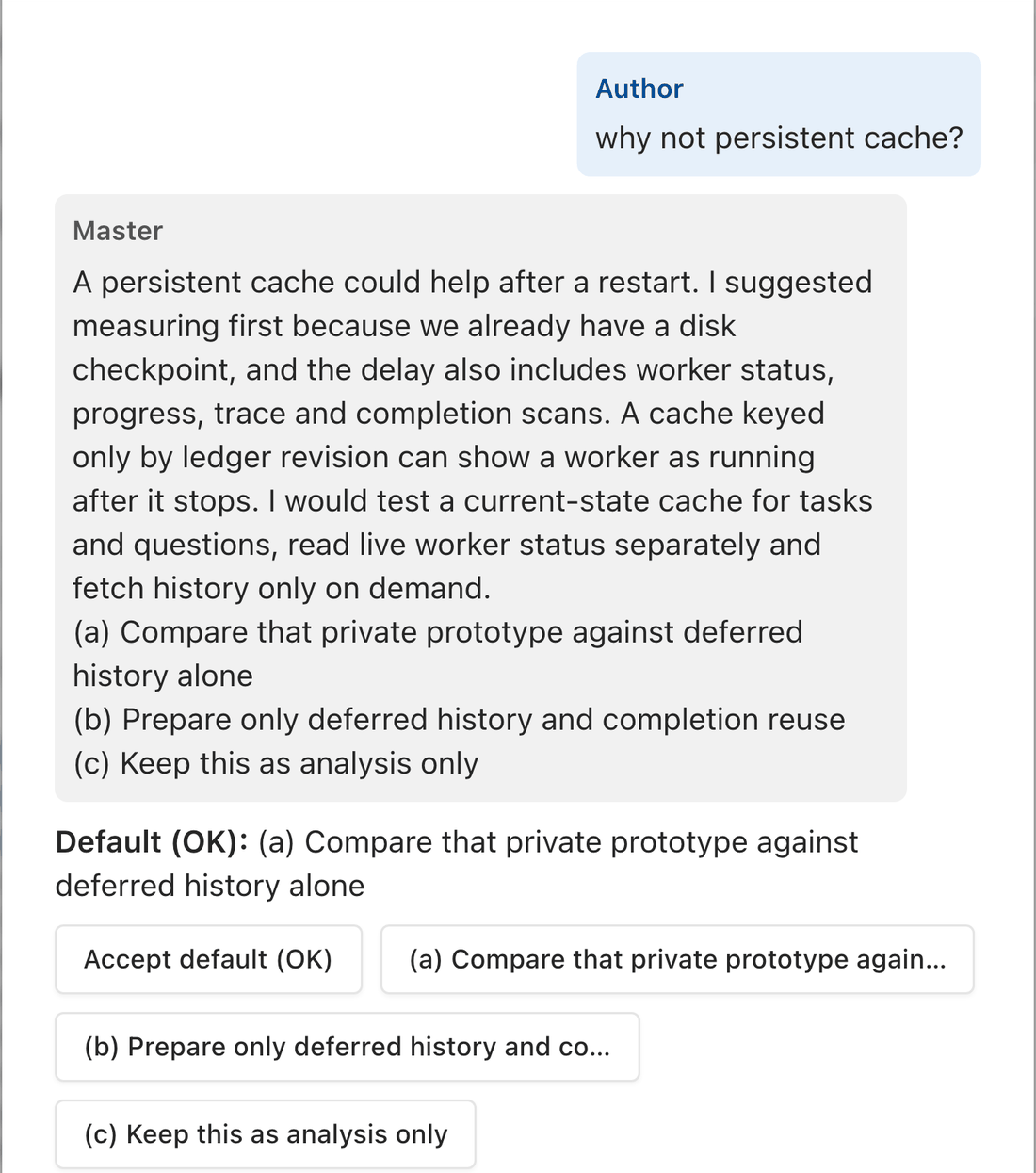}}
\end{minipage}\hfill
\begin{minipage}[c]{0.505\textwidth}
\centering
\fcolorbox{main!40}{white}{\includegraphics[width=\dimexpr\linewidth-2\fboxsep-2\fboxrule\relax]{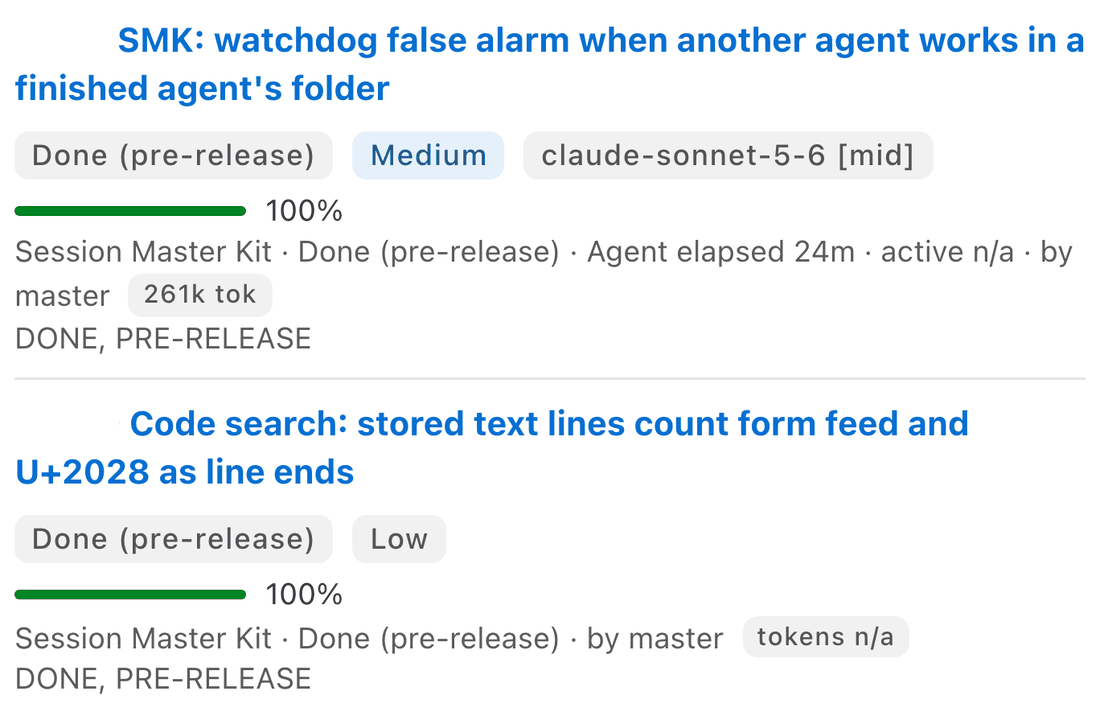}}
\end{minipage}
\caption{Cropped dashboard records with identifiers removed. The master offers choices and recommends a default (left). Two completed tasks await release (right).}
\label{fig:dash}
\end{figure}

\paragraph{Evidence.}
This report follows one installation, using the case study guidelines of Runeson and H\"ost~\cite{runeson2009case}.
Read-only scripts summarized the ledger, status files and token records.
The description follows release 15.17.0 of January 1, 2027. The ledger snapshot remains fixed at December 27, 2026, 15:00 UTC.
The earlier description covered version 15.2.0. The orchestration hook was recorded with 15.7.0, the queue with 15.8.0 and the extensions to questions and review limits through 15.10.0.
Values called \emph{recorded} come from analyses made at the time.
The comparisons of agent starts and test machines cover December 26 and 27, the review trials December 27 and 28. Later measurements carry their own dates.
Two records of the same worker start within a minute count as one run.
Context sizes include cached input. Most end-of-run token totals exclude cache reads. The symbols k and M denote thousand and million.

\section{Persisted decisions and token use}
\label{sec:mech}

\subsection{Decisions that persist}
\label{sec:persist}

\paragraph{One ledger for tasks and questions.}
Every accepted change to a task or question is appended to a ledger as a new revision with its writer, operation, and new values.
Readable task and question lists are generated from it.
Earlier revisions stay available, in the active file or its archived segments, so the ledger is both the working state and the audit trail, and it is the main source of this paper.
Figure~\ref{fig:dash} (right) shows tasks of the ledger as the dashboard lists them.
At the time of the snapshot it held 37{,}441 revisions.

\paragraph{Questions with a recommended answer.}
A question in chat can interrupt work and soon disappear among later messages.
In the kit, every question is a numbered thread in the ledger, and the dashboard shows it like a chat, with the messages of both sides.
The master prepares the decision by writing ready-made choices with their consequences and putting its recommendation first, marked as the default.
The human can accept the default, pick another choice or write free text.
Of the 363 questions with a default answered by December 23, 183 (50.4\%) received a first answer beginning with a choice letter or accepting with OK.
Follow-ups keep the same number, so the question, its options, and the final answer stay together, and the master continues with independent work while a question is open.
Figure~\ref{fig:dash} (left) shows one thread with its choices and default.
A default is a recommendation. Silence never approves a new requirement.
At the December 27 snapshot the master had opened 751 questions, 458 of them (61.0\%) with a default, a convention that later became a rule.

\paragraph{Additions to the questions.}
Between December 24 and 28, versions 15.3.0 to 15.10.0 of the kit extended this system in six ways.
\begin{itemize}
\item \emph{Merge and split.} The dashboard offers similar questions of a project for merging, and a thread that has come to hold two subjects can be split. A merged question stays readable inside the open one, and the tasks that wait for it follow.
\item \emph{No message passed over.} A reply of the master is refused while the thread holds a message of the human that its session has not been shown. The refusal prints the message, so no late remark is missed.
\item \emph{No work without an answer.} A task or queued job that waits for an answer to the master's request stays blocked when its question is closed without an answer, so closing a thread is never taken for consent.
\item \emph{Results return to the question.} By default, when a linked task is done, its result appears in the thread by itself, and a command lists the questions in which the master announced a message that no open task will send.
\item \emph{Script buttons.} The master can attach a prepared script to a question, for example a demonstration. The human starts it with a click, and its end is reported in the thread.
\item \emph{Answered is not closed.} An answer leaves the thread open until the master has dealt with it. By default an ordinary thread closes after seven days without a message if the human has read the master's last message and no reply or linked work remains due.
\end{itemize}
In this installation, a further hook ties releases of the kit to the ledger. It refuses to publish a version unless the recorded answer chose the option that names exactly this version.

\paragraph{Handover note and hook before compaction.}
The master keeps current work and next steps in a handover of about 60 lines. Longer-lived preferences and pitfalls go into indexed memory notes.
On Claude Code, while the master's context is at or above its limit, a hook can block automatic and manual compaction.
It checks whether the handover and, when configured, the latest memory note have been updated since the context first reached the limit. A stale file can block each attempt until it is updated.
With a ledger, a separate check looks for the names of running workers and up to 15 recent tasks in progress in the handover. For each crossing of the limit, missing names can block the end of a turn or compaction up to three times in all. After that the check only warns.
Missing files or an unavailable check can let compaction proceed.
The master remains responsible for the content. Each project keeps its rules in files that a successor can read.
After compaction the kit checks who still holds the master role and reports running and newly finished jobs.

The master can request compaction at a pause. A host extension recognizes a marker at the end of the reply and sends a short continuation prompt after compaction.
An automatic compaction can interrupt a step when the limit is reached. A requested one falls between two steps.
In one session on December 23, four such requests reduced contexts of 176k-217k tokens to 25k-27k.
A live trial confirmed the same mechanism with a second provider.
By the snapshot the hooks had recorded 901 pre-compaction events in 393 sessions. Of the events, 828 were automatic and 318 involved a master.
The counter of master claims reached 41, including changes of provider.
The ledger, handover and memory notes gave the next session the same starting point across changes of provider.

\paragraph{A hook that keeps the master to orchestration.}
Whatever the master reads or writes stays in its context and is processed again with every later request.
The master is therefore meant to plan, decide, and check, while workers write the code.
A local hook checks each tool call of the master before it runs.
It refuses edits to code, tests and scripts as well as requests to analyze pictures.
The refusal names the way to hand the work to a worker, which reports the result in words.
Builds, test runs, inline programs of more than 15 lines, reads of whole large code files, and long series of searches pass with a hint that they belong to a worker.
Documents, notes, and briefs remain the master's own work.
For an urgent case, the master can lift the refusal for up to 60min with a written reason, which is logged and shown in the status.
In a replay of 9{,}888 recorded tool calls of a master over three days, the hook would have refused 854 (9\%), with about 1.1M of the 9.0M tokens of all these calls.
In operation, it refused 9 of 2{,}206 calls in the 22h from its first refusal to the snapshot, and the master used the exception five times.

\subsection{Optimized token use}
\label{sec:tokens}

Table~\ref{tab:tokens} separates changes in the size of live contexts from comparisons on the same input.

\paragraph{Context limits.}
A short context costs less to process and leaves less material in the middle of the window, where models use information less well~\cite{liu2023lost}.
Of 518 workers, the 242 that passed 200k tokens accounted for 84\% of worker input.
The kit therefore sets one limit per provider and role, which balances the tokens saved by a lower limit against the handovers saved by a higher one.
In this installation, the ordinary Claude Code worker limit was 230k tokens.
The master limit was set to 220k on December 22, 400k on December 24, 500k on December 27 and 280k on December 28. It has been 400k since December 29.

\paragraph{What happens at the limit, by role.}
The master, coding agents, review agents, and research agents keep their state in different places, so the kit treats a full context differently for each.
\begin{itemize}
\item \emph{The master compacts its own session} at a pause between two steps (Section~\ref{sec:persist}).
Before that, it moves facts and decisions worth keeping into documents and memory notes.
Written instructions then tell the model what the summary must hold, such as open orders, running work, and the next step, and what it leaves out because a file already holds it.
\item \emph{A coding agent is replaced.}
When it reaches its limit, it finishes if little work remains. Otherwise it saves its state in its status file and stops. The master starts a fresh agent, which reads the brief, the status file and the changed code.
\item \emph{A review agent gets the largest context window of its model by default} and appends every fault to a file as soon as it finds it, before it reads on.
Joint reviews are limited in size beforehand. A review started through the runner or queue cannot pass after compaction or a stop at the limit. By default the kit splits an overlong joint review in two and queues both parts again.
The reason for the larger window is that in a trial on the same ten changes, two reviews that required compaction found 14 and 13 of 20 planted faults. Two runs with a larger window needed no compaction and found 17 each. Their instructions also differed (Section~\ref{sec:principles}).
\item \emph{A research agent has a limit of its own,} by default the model window less a 34k reserve.
Like a reviewer, it compares many sources with each other. The project files do not hold all the material it has read.
It writes its result to a report, so that the master takes in a short summary and opens the report only when it needs the details.
\end{itemize}

\paragraph{Smaller measures.}
Several further measures keep text out of a context or keep its price low. Their effects were not measured one by one.
With a 1h cache, the Claude Code extension can compact a quiet master session before the cache expires, so that the next message does not write the whole conversation again. The defaults require at least 150k tokens, 50min without a main request and no active turn.
An optional hook notices when an agent reads the same unchanged file for the third time and points it to the search index.
A worker reports in a few lines and leaves the details in its status file.
Messages that do not need the master at once are collected and wake it together.
Where the host supplies estimates, the dashboard warns by default when tool descriptions add more than 3{,}000 tokens per request.
The kit recommends context limits from recorded sessions. The developer chooses whether to apply them.

\begin{table}[t!]
\centering\small
\begin{tabularx}{\dimexpr\textwidth-2\tabcolsep\relax}{@{}X l r r@{}}
\toprule\rowcolor{light}\rule{0pt}{2.5ex}%
Input & Unit & Baseline & Comparison\\
\midrule
\multicolumn{4}{@{}l}{\emph{Contexts in two periods} (before / after)}\\
Average context per request, main sessions & tokens & 380k & 185k\\
Largest context of an agent & tokens & 966k & 367k\\
Agent transcripts that passed 200k tokens & share & 50\% & 42\%\\
\addlinespace
\multicolumn{4}{@{}l}{\emph{Short start load}}\\
Five files loaded into every session & bytes & 79{,}024 & 59{,}393\\
Start context of a worker, full / reduced tool set & tokens & 39.4k & 22.9k\\
Tool descriptions of one tool server, 127 / 21 tools & tokens & 14k & 1.9k\\
\addlinespace
\multicolumn{4}{@{}l}{\emph{Fresh workers and cache lifetime} (new tokens)}\\
Worker, OpenAI model, inherited conversation / fresh native agent & tokens & 83.7k & 9.5k\\
Worker, Anthropic model, fresh native agent / separate process & tokens & 100.1k & 79.0k\\
Context written again after a pause of 7min, cache of 5min / 1h & tokens & 22.0k & 41\\
\addlinespace
\multicolumn{4}{@{}l}{\emph{Search index} (totals of 20 lookups each)}\\
Documentation, whole files / index & tokens & 500k & 21k\\
Documentation, agents' own text search / index & tokens & 26k & 21k\\
Code, whole files / index & tokens & 227k & 6.9k\\
Code, agents' own text search / index & tokens & 17.8k & 6.9k\\
\bottomrule
\end{tabularx}
\caption{Repeated input. The first group compares periods before and after shorter startup files and session resets came into use. Fixed limits followed later. New tokens include output and input outside cache reads. The worker rows average two and three runs per mode, respectively. The cache row uses one run per lifetime. Tool and search estimates use character counts. Text search covers the first step only, and the whole-file baseline caps each code file at 25k tokens.}
\label{tab:tokens}
\end{table}

\paragraph{A short start load.}
The start load is paid for by every session and worker, and again in every later request, so each saved line pays off many times.
Rules keep their full text, while quotations and history move to background files that are read on demand.
Two rounds of editing reduced the combined size of the five startup files by 24.8\%.
Tool descriptions are part of the same cost.
Grouping 127 tools of a server into 21 reduced the descriptions from about 14k to 1.9k tokens.
Tool servers are off by default and are switched on for the jobs that need them.

\paragraph{Fresh workers.}
A worker that inherits the conversation of the master carries its whole length.
For independent work, a fresh worker needs only the project instructions and brief to begin.
On one review task with an OpenAI model, all runs reached the same result. A fresh native agent of the host used 9.5k new tokens, a separate process 16.2k, and an agent with the inherited conversation 83.7k.
On a longer task with an Anthropic model, separate processes needed 21\% fewer new tokens than fresh native agents, as a larger part of their start was read from the cache. Their list price was higher, since they wrote to a longer-lived and more expensive cache.
The launch mode is therefore a setting for each provider.

\paragraph{Cache lifetime.}
A provider can reuse the common beginning of successive requests. A pause longer than the cache lifetime can require a fresh write of the whole prefix.
In an earlier sample with a 5min cache, waits of 9-10min for tests accounted for 62 rewrites and 16.3M of 22.2M cache-write tokens.
Table~\ref{tab:tokens} shows the effect of a single 7min pause.

The records for Anthropic models show how repeated reads extend the lifetime.
In 480 stretches lasting over 1h without a change of model, compaction or a pause of 1h, all 9{,}991 requests after the first hour still read at least 98\% of the initial prefix from cache.
The longest stretch lasted 14.1h. With a 5min lifetime, 2{,}184 of 2{,}185 requests after the first 5min met the same criterion.

A 1h write cost 1.6 times as much as a 5min write at the list prices used here.
The longer lifetime pays off when enough pauses last between 5min and 60min to offset the extra cost of writing the cache.
In the week ending December 28, workers paused for 5-60min about 4.1 times per active hour, and the master 1.8 times. Active time excludes pauses over 1h.
The estimated break-even rates were 0.9 and 1.2 such pauses per active hour, respectively.
A command was running during 96\% of the workers' pauses in this range. The master usually waited for a message.
For the same requests, a uniform 5min lifetime would have increased estimated input cost by 45\% (Table~\ref{tab:lifetime}).
The kit recommends a lifetime separately for the master and workers.

\begin{table}[ht]
\centering\small
\begin{tabularx}{\dimexpr\textwidth-2\tabcolsep\relax}{@{}Xrr@{}}
\toprule\rowcolor{light}\rule{0pt}{2.5ex}%
Input cost (US dollars) & Recorded mix (mostly 1h) & Uniform 5min\\
\midrule
Master & 942 & 1{,}014\\
Workers & 2{,}475 & 3{,}976\\
Nested agents and other interactive sessions & 980 & 1{,}364\\
\midrule
All sessions together & 4{,}397 & 6{,}354\\
\bottomrule
\end{tabularx}
\caption{Estimated input costs at list prices for seven days of Anthropic requests ending December 28. Both columns use the same request times and sizes. The first applies the recorded lifetimes (15\% of writes by token count used 5min) and comes within 1\% of the cost based on recorded usage. The master used 1h throughout and workers almost throughout. Nested agents initially wrote mostly with 5min. The comparison excludes output and 320 requests to the smallest model.}
\label{tab:lifetime}
\end{table}

\paragraph{A search index instead of whole files.}
A rule or a method is often a few lines in a long file.
Two local databases hold the documentation, split at headings, and the code, split into symbols with their callers, both with BM25 ranking~\cite{robertson2009bm25}, and a query returns the best sections instead of a file.
For 19 of 20 documentation lookups from real transcripts, a reader found the required rule among the first three sections. All 20 code lookups returned the required symbol or file.
The index returned 19\% less text for documents and 61\% less for code than the first step of the agents' own text search.
Keyword ranking alone is used, because an automatic check on the same documentation queries counted 18 hits for it and 17 after a small local embedding model was added.
A later automatic evaluation reported a mean reciprocal rank among the first ten results (MRR@10) of 0.73 for documentation and 0.82 for code.
In 962 searches logged through December 23, agents opened a listed result in 20\% of cases, searched the index again in 18\% and turned to text search in 43\%. For the 189 searches followed by opening a result, the mean reciprocal rank of the opened result among the first ten was 0.61.

\paragraph{Finding earlier decisions in the logs.}
The ledger records an answer, but the developer may have explained the reason in an earlier conversation.
A local index searches Claude Code, Codex and Antigravity logs, worker reports and ledger answers.
An agent can look up what the developer said or decided, why a command failed, or how an earlier job ended.
An agent uses it before it asks the developer again, after a compaction, and when a known failure returns.
The search tries related words when exact matching yields nothing. Configured filters exclude selected projects and topics.

In a trial of the local search before its inclusion in release 15.12.0, indexing 14.6GB of logs took about 90s and produced a 23MB database. A query took about 0.1s.
The expected fact appeared among the first five results for 19 of 20 questions, compared with 11 for the earlier search.
In a separate comparison on 15 questions, the index returned about 600 tokens per query. The median for plain text search was about 26k.

\paragraph{Model tiers.}
Each brief names a tier, from \emph{light} for lookups to \emph{deep} for research, and a configuration maps tiers to the models of each provider.
The two highest tiers need a written reason, so that routine work goes to smaller models.
Between the two periods of Table~\ref{tab:tokens}, the share of agent requests served by the middle model rose from 11\% to 27\%.
The worker launcher refuses a start at a reported quota of 2\% or less. An unknown balance permits a start.

\paragraph{Mixed providers.}
Workers of several providers run side by side under one master.
Of 3{,}735 recorded worker runs, 64\% used Anthropic models, 32\% OpenAI models, and the rest other or unrecorded ones.
Work is routed by strength, for example graphics to one provider and changes across many files to another, and by the quota that is left, so the loop goes on when one allowance runs out.
The same brief, status file and ledger allow a worker from another provider to continue the task. Workers from both provider families contributed to 72 tasks.

\paragraph{Counting the tokens of workers.}
Tracking what workers spend is not straightforward.
Some hosts include cached input in the total, and others list it separately.
A nested agent can have its own transcript, so adding parent and child can count the same tokens twice.
Of the recorded runs, 2{,}591 (69\%) include a token count.
The kit therefore reads the transcripts where they exist, keeps new input, cache writes, cache reads, and output apart, and marks a task's total as partial when a run has no count.

\paragraph{Who uses the tokens.}
In the seven days ending at 12:15:36.250 UTC on January 1, 2027, one installation recorded 488.3M fresh tokens.
The count includes new input, cache writes and output, and excludes cache reads.
The master, which plans and checks the work, used 13.9\%, coding agents 64.1\%, reviewers 17.4\% and other agents 3.3\%.
This count groups research agents with other agents and leaves 1.3\% of the tokens unassigned.
That week, the same percentage reduction in token use would have saved more tokens across the workers than in the master session.

\subsection{Ways to start an agent}
\label{sec:starts}

When an agent has finished a task, the next one can be handed out in five ways.
A \emph{separate process} is a new command-line program for the task.
An \emph{emptied session} keeps the program and clears its conversation first. A \emph{follow-up} sends the task into the conversation as it is.
A \emph{fork} is a sub-agent that inherits the conversation of its parent, and a \emph{fresh sub-agent} starts inside the parent's session with the task text only.
Table~\ref{tab:starts} compares these modes on a short task. Agents read the rules and a 200-line data file and answered questions about the file.
All tested launch modes gave correct answers about the files.

\begin{table}[ht]
\centering\small
\setlength{\tabcolsep}{4.5pt}
\begin{tabular}{@{}l rrr >{\hspace{9pt}}rrr >{\hspace{9pt}}rrr@{}}
\toprule\rowcolor{light}\rule{0pt}{2.5ex}%
 & \multicolumn{3}{c}{Claude Code} & \multicolumn{3}{c}{Codex} & \multicolumn{3}{c}{Gemini}\\
\rowcolor{light}Way to start & New & Cached & Cost & New & Cached & Cost & New & Cached & Cost\\
\midrule
Separate process & 25.6k & 27.3k & 11.0 & 11.1k & 28.8k & 2.6 & 25.7k & 17.2k & 4.6\\
Emptied session & 25.7k & 27.4k & 11.1 & 12.2k & 28.4k & 2.9 & - & - & -\\
Follow-up, not emptied & 11.2k & 64.0k & 5.6 & 8.0k & 47.8k & 2.2 & 11.5k & 49.9k & 2.6\\
\addlinespace
\multicolumn{10}{@{}l}{\emph{Sub-agent of a small parent} (16k to 23k tokens)}\\
Fork & 12.1k & 69.3k & 4.8 & 8.9k & 34.6k & 2.3 & - & - & -\\
Fresh & 26.7k & 21.0k & 7.3 & 11.7k & 26.9k & 2.7 & - & - & -\\
\addlinespace
\multicolumn{10}{@{}l}{\emph{Sub-agent of a large parent} (97k to 128k tokens)}\\
Fork & 12.1k & 294.6k & 7.0 & 8.9k & 237.8k & 4.3 & - & - & -\\
Fresh & 24.0k & 23.8k & 6.7 & 11.8k & 26.9k & 2.7 & - & - & -\\
\bottomrule
\end{tabular}
\caption{Five launch modes. New and cached columns give input tokens. Cost is in US cents at December 27 list prices. The first three rows average five runs per cell (two for Gemini). Sub-agent cells average two runs except for one fresh Claude Code run with a large parent. Hosts were Claude Code 2.1.352 with Claude Sonnet 5.6, Codex CLI 0.180.0 with GPT-6.2 Sol and Antigravity CLI 1.6.4 with Gemini Helium. Antigravity did not offer non-interactive clearing. Its sub-agents were outside the trial. The parent's own two or three requests are excluded. They cost 1.4 and 2.9 cents for small and large Claude Code parents and 1.1 and 4.1 cents for Codex.}
\label{tab:starts}
\end{table}

\paragraph{Emptying a session and starting a process.}
The provider caches the beginning of a request, so a new process can reuse the same cached text as an emptied session.
Total input differed by less than 1\% for Claude Code and about 2\% for Codex. The emptied sessions finished 1.5s and 0.7s earlier, respectively.

\paragraph{Follow-ups and forks.}
A follow-up without emptying halved the price of the next small task with Claude Code and lowered it by 43\% with Gemini and by 16\% with Codex.
The old conversation stays, however, and is read again at every later step, so this way suits a short addition to the same task.
A fork can reuse what the parent already knows. For a small parent, a fork cost 35\% less than a fresh sub-agent with Claude Code and 17\% less with Codex.
With a large parent, the fork reads the whole conversation at every step, and the fresh sub-agent was the cheaper one.

\paragraph{The start is a small part of the cost.}
In the records of 20 recent worker agents on Anthropic models, the first request was a median of 2.6\% of the agent's cost and 2.8\% of the cost of all 20 together.
The small share leaves room to choose a launch mode for other reasons. A separate process gives the worker its own folder, model, permissions and usage record and lets it outlive its parent.

\subsection{Supporting mechanisms}
\label{sec:support}

\paragraph{Isolated copies.}
Workers can edit separate copies of the same source tree. On a file system with copy-on-write support, unchanged data can stay shared.
This makes a copy quick to prepare and keeps its initial storage cost low.
One laptop with a 926GB disk held 122 copies and saved states with a combined nominal size of 593GB.
A three-way merge stops at a conflict or a failing configured test.
The master settles conflicts before continuing.
From December 15 to 20, 271 copies were merged. The recorded wait from the end of a worker to its merge was about 2min. A partial log showed conflicts in 13 of 40 copies.
Merging one by one can become a bottleneck as the number of workers grows. Joint batches (Section~\ref{sec:joint}) reduce the number of merges into the main tree.

\paragraph{Inbox, status files, and task loop.}
Workers report through an inbox that survives restarts and through one status file each, which they close with a fixed line such as \emph{done}, \emph{failed}, or \emph{handoff}.
A missing status line makes a silent stop visible.
A background loop compares the ledger, the running processes, and the status files, and alerts the master to finished workers and to tasks that are ready.

\paragraph{Moving tests off the developer's machine.}
A full run of about 310 test files took about 10min in containers on a second computer.
Each container starts clean, leaving the developer's laptop available for agents and targeted tests.
The developer judged that separate copies and a dedicated test machine brought the largest improvement in daily work. Workers could edit in parallel while tests ran elsewhere.
Section~\ref{sec:queue} describes the subsequent expansion to two test machines.

\paragraph{One dashboard for the human.}
The dashboard gathers what the human needs to steer the loop.
The developer particularly valued searching earlier questions by meaning, seeing the remaining allowance for each provider and tracking context size, database activity and token use.
The kit also recommends values for its own settings, such as the context limits, from the recorded use, applied with one click.

\paragraph{Self-improvement notes.}
The kit checks its own operation and records what should be better as numbered notes, for example when a model returns partial results on hard jobs.
The master treats an open note like a reported fault. The master closes a note when the improvement is in place or the problem no longer occurs.

\paragraph{A separate reviewer.}
Models correct their own reasoning poorly without outside feedback~\cite{huang2023selfcorrect}, and model judges have biases of their own~\cite{zheng2023judging}.
Changes to the kit are therefore reviewed by a separate agent that did not write the code.
The reviewer assumes the code is wrong and accepts no claim without an independent check. In the trials the reviewers planted faults in private copies, as in mutation testing~\cite{demillo1978hints,jia2011mutation}.
A planted fault that the tests miss is reported as a missing test, unless the change makes no difference to the behavior.
Since December 29, this installation has reserved fault planting for code where a fault could lose data.

\paragraph{Which findings hold up a release.}
Joint reviews grade findings in three classes.
A \emph{critical} fault loses or damages data, exposes a secret or makes the program unusable.
A \emph{major} fault gives a wrong result or fails in normal use. An omitted grade counts as major.
Both grades require repair and a further check of the repair.
\emph{Minor} findings, including missing tests, stay on record for later work and allow the release to proceed.
The grades give the rounds of review and repair an end, because a strict reviewer can keep finding minor faults.

\paragraph{Checking the rules themselves.}
Where possible, a new rule requires a check in the tool before the action, otherwise in a hook or a test. The refusal names the rule and explains how to proceed, so an agent that has forgotten it can still follow it.
A silent check is hard to distinguish from a broken one.
The installation therefore pairs a new check with a test that deliberately breaks the rule and expects a refusal.
Of 15 rules checked on December 30, 11 already had such tests. Four new tests covered the rest.

\subsection{One queue for the test machines}
\label{sec:queue}

\paragraph{Test queue.}
Two test machines with eight and four processor cores share a queue with the developer's laptop, which serves as the last choice.
One queue serves all projects.
Jobs specify processor cores, memory, estimated duration and requirements such as the operating system.
The queue uses earlier runs to estimate each job's duration and initially chooses the machine with the earliest predicted finish.
An optional best-fit rule decides between machines that would finish at about the same time.
One lock guards the queue, so each free place is given out once and no agent waits in a loop of its own.
The files of the job are copied to the machine, and its output, exit code, and result files come back to the agent that asked.
The kit samples processor, memory, disk and network use and the activity of each running job about every 15s.
The dashboard shows these curves and gives the reason why a job still waits.

\paragraph{Grooming.}
A queue that places each job once keeps its early choices when the situation changes.
The kit therefore plans all waiting jobs again together, at every change and at least every 30s.
It respects priorities and dependencies. Within a priority group, jobs waiting at least 60min go first, oldest first.
This prevents the same eligible job from being passed over repeatedly.
The planner first minimizes time beyond this bound, then idle time while eligible jobs wait, then slowdown.
It begins with the longest job, tries all orders for up to six jobs and considers moving individual jobs between positions or machines within a search budget of 0.1s.
A preference for a machine can yield to an earlier finish elsewhere. The dashboard explains each move.
A job that requires a particular machine can give a reason to stay there.

A replay of 146 jobs recorded on December 26 separates the two steps.
With 93 jobs tied to a machine as recorded, idle time summed over both machines while eligible work waited was 172min. Free assignment reduced it to 17min and replanning brought it to 8min.
The longest waits were 96min, 90min and 34min, respectively. Mean waits were 4.7min, 2.8min and 3.3min.
The plan favors keeping machines in use over minimizing mean wait.
Replanning alone, with assignments fixed, left 164min idle.
The replay uses the recorded run times, doubled for a move to the smaller machine and halved for one to the larger, without a model of load.

\begin{table}[ht]
\centering\small
\begin{tabular}{@{}l r >{\hspace{9pt}}rr >{\hspace{9pt}}rr@{}}
\toprule\rowcolor{light}\rule{0pt}{2.5ex}%
 & & \multicolumn{2}{c}{Larger (8 cores)} & \multicolumn{2}{c}{Smaller (4 cores)}\\
\rowcolor{light}Form of the queue & Recorded & Idle, job waits & Busy & Idle, job waits & Busy\\
\midrule
Most tests fixed to one machine & 7.5h & 25\% & 50\% & 13\% & 42\%\\
Free choice of machine & 8.5h & 11\% & 71\% & 7\% & 67\%\\
Free choice and grooming & 5.3h & 8\% & 68\% & 4\% & 64\%\\
\bottomrule
\end{tabular}
\caption{Shares of processor time on December 26 and 27. The remaining time was idle with no eligible job waiting. The three periods (16:30-24:00, 0:00-8:30 and 9:10-14:30) differed in workload and load limits.}
\label{tab:queue}
\end{table}

Table~\ref{tab:queue} shows the use in operation.
With the free choice of machine, the processor time that was idle while a job waited fell from 25\% to 11\% on the larger machine and from 13\% to 7\% on the smaller one, and both machines were busier.
With replanning, the corresponding shares were 8\% and 4\%. The last 2.9h before replanning had a lighter load and shares of 2\% and 4\%.
The observations describe the queue under different loads. The replay separates the effect of replanning from that of machine choice.

\paragraph{Flaky tests.}
A failure that disappears on the same files can send a worker looking for a fault unrelated to its change.
Repeated false alarms can also teach workers to ignore genuine failures.
The local test runner repeats a failing file in isolation. If a background job fails or reaches its time limit, the runner retries the file at normal priority.
The analysis counted a failure followed by a pass on unchanged files as flaky.
A pass after an edit does not establish flakiness.
Across 356 runs on December 29-31, the investigation traced eight causes to 13 test files.
One file accounted for 11 such failures. Two cases could start within a single tick of the file clock and produce identical records. Giving each case distinct timestamps separated the records.
Other failures arose when a busy machine took longer than a test allowed.
In the 13 files, 17 failures at the lowest priority were followed by passes at normal priority. Background jobs run alongside other work, so retrying at normal priority helps distinguish delays under load from repeatable faults.

\section{Results from six projects}
\label{sec:compare}

At the time of the snapshot, the shared ledger held 2{,}083 tasks, of which 1{,}975 were done.
The kit and the two Java projects accounted for 2{,}067 of them (99\%) and are shown in Table~\ref{tab:projects}.
Project B opened its first task on December 22 and had 87 tasks at the snapshot, five days later.
Of the three research projects, one had 14 tasks with 11 done. The other two each had one completed task.

\begin{table}[ht]
\centering\small
\begin{tabular}{@{}lrrrr@{}}
\toprule\rowcolor{light}\rule{0pt}{2.5ex}%
 & Kit & Project A & Project B & All six\\
\midrule
Tasks opened & 1{,}259 & 721 & 87 & 2{,}083\\
Tasks done & 1{,}226 & 666 & 70 & 1{,}975\\
Reopened after done & 17 (1.4\%) & 14 (2.1\%) & 0 & 31 (1.6\%)\\
Time to first completion, median & 30.6min & 27.7min & 1.6h & 30.7min\\
Time to first completion, 90th percentile & 11.9h & 10.0h & 14.3h & 11.7h\\
Agent runs & 1{,}805 & 1{,}744 & 174 & 3{,}735\\
Tokens reported by runs & 254.4M & 253.5M & 33.6M & 543.1M\\
\bottomrule
\end{tabular}
\caption{Ledger snapshot on December 27. The three largest projects are shown individually. Time to first completion includes waits and uses tasks with both timestamps ($n=1{,}201$, 613, 70 and 1{,}897, respectively). Reopening rates use completed tasks. Token totals include only runs with a recorded count.}
\label{tab:projects}
\end{table}

\paragraph{Tasks.}
The six projects included two large applications, a developer tool and research.
The median time from adding a task to its first completion was 30.6min in the kit, 27.7min in project A, and 1.6h in project B.
Among tasks included in the run analysis, 31 of 70 (44\%) in project B had at least two runs before completion, compared with 257 of 1{,}201 (21\%) in the kit and 199 of 619 (32\%) in project A.
The closing notes through December 23 indicated that about 1\% of completed tasks ended because another task took over the work.
Of the 1{,}975 tasks counted as done, 1{,}959 were closed and 16 awaited release.

The tasks differ in size, and the number of worker runs is a rough measure of it.
Tasks without a recorded run took a median of 12.8min, tasks with one run 24.1min, with two to four runs 1.2h, and with five or more 8.3h.
In total 31 tasks (1.6\%) were reopened, half of them within 37min after completion.
The rate was 0.4\% without a recorded run, 1.9\% with one, 3.0\% with two to four, and 2.0\% with five or more, and it was 2.4\% among the 1{,}063 tasks that had been observed for at least a week.

\paragraph{Reviews of changes.}
The reviewer reports weaknesses before a change is released.
In the kit, 21 review jobs had a verdict by December 23, and their first rounds reported 331 candidate faults and missing tests, with a median of 11 per job.
Seven of the jobs had ended with a pass by then, after two, three, or five rounds. The findings of the others went to repair or, for part of the missing tests, to the next version.
In project A, one such job identified 3 faults and passed in the second round.

\paragraph{One joint review against single reviews.}
\phantomsection\label{sec:joint}
When several changes are ready at once, one review of the joined tree promises less work than a review for each.
Both forms were compared on seven changes of the kit whose first versions were still available.
Seven single reviews had reported 56 findings on them.
A new reviewer, with the same model and instructions and without knowledge of these findings, then checked all seven changes in one tree and reported 32.
A further agent matched the two lists without knowing which review a finding came from, and checked each unmatched finding. The agent excluded nine findings it could not reproduce, three with no effect on behavior and three already present in the original code.

Single reviews identified 51 of the 59 remaining findings (86\%) and the joint review identified 22 (37\%). The respective counts were 19 and 11 of 23 faults and 32 and 11 of 36 missing tests.
The joint review used 36\% fewer new tokens (0.65M against 1.02M) and reported 34 findings per million new tokens against 50 for the single reviews.
The single reviews together planted 316 faults and the joint review 171. This difference matters when a missed planted fault counts as a missing test.
The joint review contributed eight findings missed by the single reviews, including four faults. The two forms can complement each other, with single reviews where depth matters and a joint pass over the merged tree.

\paragraph{Scheduling joint reviews.}
In the week to December 28, changes were grouped by hand. Only 14 of 250 first reviews covered at least two tasks.
Some changes were reviewed more than once. A replay grouped 136 distinct changes by project and hour under the then proposed limit of eight changes.
It treated the 16 changes first reviewed within 2h of a release as urgent and sent each straight to review.
This yielded 83 reviews instead of 136, with 58\% of changes reviewed jointly and a mean wait of 28min across all changes.
Without that exception, intervals of 30min, 60min and 120min yielded 89, 73 and 58 reviews, with mean waits of 16min, 33min and 63min.

Version 15.3.0 introduced joining changes for one test run. Version 15.10.0 added limits on joint reviews and a repeat for a review that overran its window.
Version 15.12.0 introduced scheduled joint reviews with a configurable interval.
When enabled, the kit lists eligible patches and changed copies from completed coding jobs automatically.
By default a batch starts on the next full hour. Urgent work and changes marked for release start immediately.
Since version 15.16.0 a batch starts early at four changes or 300KB.
The master can then join the changes, run the tests once and request review.
Reducing the number of reviews saves work only if the reviews still find the faults. The single reviews found 86\% of the combined findings and the joint review 37\%. The size limits and larger window therefore apply to scheduled reviews as well (Section~\ref{sec:principles}).

\paragraph{Reviews of whole code bases.}
Teams of review agents also read the code of both Java projects, each in about one hour.
For project A (422{,}886 lines in 41 areas, 8 of them read in part) the review's own agents confirmed 305 findings, about 219 after removing duplicates, 1 of them critical.
For project B (54{,}763 lines), a review with a different method confirmed 204 findings in the same way, 11 of them critical.

\paragraph{Scope and limitations.}
One developer, the author of the kit and this paper, used it on six projects. Three accounted for 99\% of the tasks.
Reopening measures recorded rework. Its causes were not classified and longer-term maintainability was outside the observation period.
Workloads and several settings changed together, so the comparisons across periods describe this installation as a whole.
The launch trial used short tasks with one model per provider. The cache comparison prices one week's input at list rates, which need not reflect subscription usage.
The start load, worker launch modes, single-pause cache comparison, tool descriptions and lookups were compared on the same material. The early worker and cache comparisons in Table~\ref{tab:tokens} used one to three runs per mode. The later launch trial in Section~\ref{sec:starts} is set against the records of 20 working agents.
The weight of cache writes in the subscription allowance was unavailable. Cached input costs less than new input, so reducing the context can save a smaller share of cost than of tokens.

The builders of the log index wrote its test questions. Search output measures text returned, and an answer read directly in a result can leave no record of a file being opened.
The comparisons did not measure tokens up to a correct answer or the effect on completed tasks.
The comparison of single and joint reviews used one run per approach. The joint tree included additional changes.
Both forms used one model. The comparison covered neither joint test runs nor repairs.
The scheduling replay used release proximity as a proxy for urgency and omitted size and compatibility checks.
The records did not label pre-release reviews, and incompatible changes can require more reviews in practice.
In the window trials, the larger-window briefs also asked reviewers to retain earlier details. The stricter trial changed both instructions and effort, and different agents scored the findings.
The small trials cannot isolate the effects of window size, compaction, instructions or effort. Faults planted for a trial can also differ from faults that occur in development.

\clearpage
\section{What did not work}
\label{sec:failed}

Table~\ref{tab:failed} links each change of practice to an observation that prompted it.

\begin{table}[!h]
\centering\footnotesize
\begin{tabularx}{\dimexpr\textwidth-2\tabcolsep\relax}{@{}>{\raggedright\arraybackslash}p{0.27\textwidth}>{\raggedright\arraybackslash}X>{\raggedright\arraybackslash}p{0.31\textwidth}@{}}
\toprule\rowcolor{light}\rule{0pt}{2.5ex}%
Tried & Why it did not fit & Practice in this installation\\
\midrule
Hybrid keyword and embedding search of documents for agents & 0.36s a search, 0.10s with keywords alone & Keywords. Embeddings only for question search\\
\addlinespace[1pt]
Tool servers that list many tools & The list is sent with every request. All 127 tools took about 14k tokens & 21 tool groups. Servers off until a job needs them\\
\addlinespace[1pt]
Reminders to compact or start a new session by hand & Easily missed during work & Automatic compaction at the limit, and compaction requested at a pause\\
\addlinespace[1pt]
Local language models as helpers & 9.3GB of GPU memory for a 20-billion-parameter model. A very small one failed a test task & A local model only computes embeddings\\
\addlinespace[1pt]
Small free models for lookups and result reordering & Little recorded use. A free service later refused trial requests & The search index. Reordering is removed\\
\addlinespace[1pt]
A test run and a repair agent for every change & Many small changes waited for the same test machine & One test run and one repair agent for a batch of changes\\
\addlinespace[1pt]
Rules written only as text & A rule in every brief did not stop a command that ended 65 programs & Hooks refuse such commands, and coding by the master, before they run\\
\addlinespace[1pt]
The same worker resumed again and again & Each resume reads the history again. Eight resumes took about 12M of a session's 37M tokens & A context limit, then a fresh successor that reads the status file\\
\addlinespace[1pt]
Hooks worked on the ledger file under file locks & The locks caused problems. Finding a repeated request meant reading the ledger (26.7ms) & One server process with a database (0.3ms). The text ledger stays authoritative\\
\bottomrule
\end{tabularx}
\caption{Approaches that were replaced. Times and sizes are single measurements in this installation.}
\label{tab:failed}
\end{table}

\section{Design principles}
\label{sec:principles}

Seven principles follow from the records. Two further lessons concern the design of reviews.

\paragraph{Make saving state a condition of compaction.}
An agent that is told to save its state may be interrupted before it does.
Where the host permits it, the hook can hold up compaction while the session continues (Section~\ref{sec:persist}).
Requesting compaction at a pause gives the master time to finish a step and update the handover.
The next session can then read the handover even if it uses another provider.

\paragraph{Decide by results.}
The master repeats a key check and the reviewer verifies a claim independently.
A failing test is reproduced in isolation before a cause is named. The first review rounds exposed 331 candidate faults and missing tests before release.
A test that deliberately breaks a rule also checks that the rule still takes effect.

\paragraph{Give every repeated text a budget.}
Text that a hook adds stays in the context and is read again by every later request, so a reminder has a price like any other input.
The kit sends its full provider policy on the first prompt, after a new master claim and after a reset or compaction. Later changes can be sent as a short update.
The earlier practice had inserted this policy 86 times in one day, about 31k tokens.

\paragraph{Make the cheap path the default.}
Agents choose the tools they know.
Searching the index first is a rule for the master and all workers, tool servers are off until a job needs them, and high model tiers need a reason.

\paragraph{Protect the machine with mechanisms.}
Agents act on a real computer that also runs the master and the developer's programs.
In this installation a hook refuses commands that end processes by name, parallel workers edit separate copies and dedicated machines run full test suites.

\paragraph{Ask with a recommendation.}
The time of the human is the scarcest resource of a long-lived loop.
A question that arrives with its choices and a recommendation can be settled without typing, and the thread keeps the reasons for later sessions.

\paragraph{Let one master serve several projects.}
A single master session can orchestrate several projects if a framework such as this kit takes the routine functions off it.
The master then spends its context on planning, decisions, and checks, and a hook refuses the coding and picture analysis that belong to a worker (Section~\ref{sec:persist}).
Each task carries a project label, each project keeps its own rules and documents in its own repository, and a new project joins by registration, as four projects did.
The master also carries knowledge between projects, because it reads the notes and designs of all of them.
A deployment approach designed for one project, a short start script that installs Docker and starts the containers, was adopted for a second.
Performance notes measured in two projects now serve as checklists for two others.

\paragraph{Lesson learned: keep a review within one context.}
A coding agent leaves a brief, changed files and tests for a successor.
A reviewer can record each confirmed finding, but a later comparison may depend on details read much earlier.
A summary can omit those details even when the review ends with a verdict.
An overrun can therefore cost a review findings even when the agent returns a verdict, while a coding agent can resume from its files.
Studies of agent tasks report that compaction can turn unresolved issues into apparent conclusions~\cite{chen2026compactbench} and that monitors miss more dangerous actions in longer transcripts~\cite{martin2026classifier}.
In a trial on December 27, one model reviewed eight changes (341KB of changed text) once, and the same eight with two more (461KB) twice (Table~\ref{tab:reviews}).
Among the 16 planted faults common to both sets, the smaller-window reviewer found 14 in the eight-change run and 12 and 11 in the ten-change runs.
For the eight common faults that required context beyond the changed lines, the corresponding counts were six, four and four.
The reviewer found 23 of the 24 instances visible in the changed lines.
Each run required one compaction.

With the larger window, all three runs finished without compaction.
On ten changes the reviewer found 17 of 20 planted faults in both runs, compared with 14 and 13 in the smaller window.
The gain of three and four planted faults came mainly from faults that required context beyond the changed lines.
On eight changes both windows yielded 14 of 16. The larger-window runs cost about two to three times as much at list prices.
The default limits on a joint review are four changes, 300KB of changed text and 100 files.
This installation further limits groups of high-risk changes to three.

\begin{table}[ht]
\centering\small
\setlength{\tabcolsep}{4.5pt}
\begin{tabular}{@{}l rr >{\hspace{9pt}}rr >{\hspace{9pt}}rr@{}}
\toprule\rowcolor{light}\rule{0pt}{2.5ex}%
 & \multicolumn{2}{c}{Planted faults found} & Further & False & List & \\
\rowcolor{light}Review & All & Need context & real faults & alarms & price & Time\\
\midrule
Eight changes, smaller window & 14 of 16 & 6 of 8 & 33 & 13\% & \$7.70 & 15.0min\\
Eight changes, larger window & 14 of 16 & 6 of 8 & 39 & 20\% & \$15.25 & 14.9min\\
\addlinespace
Ten changes, smaller window, run 1 & 14 of 20 & 4 of 10 & 38 & 19\% & \$6.07 & 10.5min\\
Ten changes, smaller window, run 2 & 13 of 20 & 4 of 10 & 27 & 25\% & \$6.38 & 12.0min\\
Ten changes, larger window, run 1 & 17 of 20 & 7 of 10 & 43 & 21\% & \$18.68 & 15.4min\\
Ten changes, larger window, run 2 & 17 of 20 & 7 of 10 & 43 & 19\% & \$18.98 & 17.7min\\
\addlinespace
Ten changes, larger window, stricter review & 15 of 20 & 5 of 10 & 58 & 20\% & \$36.41 & 27.6min\\
\bottomrule
\end{tabular}
\caption{Joint review trials with one model. Each row represents one run. Further real faults include weak tests. The false alarm rate uses all findings as its denominator.}
\label{tab:reviews}
\end{table}

\paragraph{Lesson learned: a green test is not an attack.}
In a further trial, the same model reviewed the ten changes with the larger window, a stricter prompt, and a reasoning effort one level higher.
Under this prompt, each change fails until the reviewer has tried to break it and shows the runs.
The reviewer writes one line for each changed function, works through a fixed list of attacks, such as damaged input, two processes at once, or a crash between two steps, and makes a second pass from the last change to the first.
The last row of Table~\ref{tab:reviews} shows the trade-off.
The stricter review found 58 further real faults against 43 in each earlier large-window run on ten changes, and 15 planted faults against 17 in each.
It took 27.6min against 15.4min and 17.7min and cost about twice as much.
The shares of false alarms were similar.
The second pass gave 24 of its findings, 19 of them further real faults.
Three of the planted faults were found by no run on these changes.
At two of the five missed faults, the reviewer had accepted an existing green test. At the other three, it had never tried the input that breaks the code.

The installation now asks the reviewer to try an input of its own for each changed function.
The reviewer checks whether the test exercises the changed code, compares the result with an independent value and fails when the relevant change is removed.
Running the test alone and in another order can expose dependencies on earlier tests.
The reviewer also asks which case the test name promises but the test never tries.
A test that cannot fail counts as a finding.
The trial measured the stricter review before these additional rules took effect.

\section{Related work}
\label{sec:related}

\paragraph{Multi-agent software development.}
ChatDev~\cite{qian2023chatdev} and MetaGPT~\cite{hong2023metagpt} assign roles to LLM agents that build software in conversation, and AutoGen~\cite{wu2023autogen} is a framework for such conversations.
Cemri et al.~\cite{cemri2025fail} classify failures of multi-agent systems into system design issues, inter-agent misalignment, and task verification. The separate reviewer and the principle of deciding by results address the last group.
SWE-agent~\cite{yang2024sweagent} shows that the interface between agent and computer matters. The merged tool descriptions and the index of Section~\ref{sec:tokens} are interfaces designed for low token use.

\paragraph{Memory and long contexts.}
MemGPT~\cite{packer2023memgpt} moves information between the context window and external storage, Generative Agents~\cite{park2023generative} keep a memory stream with reflection, and Reflexion~\cite{shinn2023reflexion} stores verbal feedback for later attempts.
Recursive summarization~\cite{wang2023recursive} and prompt compression~\cite{jiang2023llmlingua} shorten the context itself.
Handover and memory notes give agents a file-based memory that the developer can read and correct.
The ledger adds the decisions of the human, with the alternatives that were offered, and keeps them after the agents that asked are gone. It applies event sourcing~\cite{fowler2005eventsourcing} and the idea of architecture decision records~\cite{nygard2011adr} to the dialog between a human and agents.

\paragraph{Retrieval.}
Lewis et al.~\cite{lewis2020rag} add retrieved text to the prompt of a generator, and RepoCoder~\cite{zhang2023repocoder} retrieves context from the repository in several rounds to complete code.
The index of the kit uses keyword ranking over headings and symbols, and agents call it as a tool when they need it.

\paragraph{Job scheduling.}
In cluster managers such as Borg~\cite{verma2015borg}, a task states its resource requirements and the system chooses the machine.
Chlum\-sk\'y et al.~\cite{chlumsky2012torque} extend the TORQUE scheduler with a plan of all jobs that can be evaluated and improved, and Klus\'a\v{c}ek and Rudov\'a~\cite{klusacek2013fairness} improve such a plan by local search for performance and fairness.
Tsafrir et al.~\cite{tsafrir2007backfilling} show that run times predicted from a user's last jobs serve backfilling better than the users' own estimates.
The queue of Section~\ref{sec:queue} applies these ideas to a few unequal machines that run the tests of many agents.

\section{Conclusion}

One developer coordinated six projects through a shared ledger. At the December 27 snapshot, 1{,}975 of 2{,}083 tasks were done.
Project B alone opened 87 tasks in five days. The shared records allowed the master to coordinate several projects at once and carry knowledge between them.
The ledger carried decisions across sessions. The log index recovered the expected fact in the first five results for 19 of 20 questions about past work.

Each role kept the state its next step required. The master refreshed its handover, coding agents left working copies, researchers wrote reports and reviewers recorded findings as they worked.
On ten changes, the two trials with a larger window and revised instructions each found 17 of 20 planted faults.
Average context per request in the main sessions fell from about 380k to 185k tokens between the recorded periods.
The timing of requests also mattered. For the week studied, a uniform 5min cache would have cost 45\% more for input than the mix in use.

Replanning with a free choice of test machine reduced idle time while work waited from 172min to 8min in the replay.
Repeating failures on unchanged files helped trace eight causes of flaky results across 13 test files.
Grades separated faults that held up release from minor findings for later work. Deliberate breaches tested the checks on 15 rules.

\paragraph{Availability.} The \href{https://github.com/lsliwko/session-master-kit}{source code} and \href{https://huggingface.co/datasets/lsliwko/session-master-kit-metrics}{cleaned metrics through December 23, 2026} are available under the MIT license. The metrics cover tasks, worker runs, questions, sessions, reviews and searches. Full records remain private.

\paragraph{Acknowledgments.} Generative AI tools were used in preparing the text. The author is responsible for it.

\footnotesize
\let\oldbib\thebibliography
\renewcommand{\thebibliography}[1]{\oldbib{#1}\setlength{\itemsep}{0pt}\setlength{\parskip}{0pt}}
\bibliographystyle{abbrv}
\bibliography{references}

\end{document}